\documentclass[11pt]{article}
\usepackage[margin=1in]{geometry}
\usepackage{graphicx,booktabs,amsmath,amssymb,hyperref,microtype}
\hypersetup{colorlinks=true,linkcolor=black,citecolor=black,urlcolor=blue}
\title{Beyond the Mask: Auditing Open-Vocabulary Segmentation Datasets with Confusable-Concept Margins}
\author{Lucas Coimbra \quad Gustavo Moreira \\[2pt] Spyglass, Brazil}
\date{December 20, 2026}
\begin{document}
\maketitle

\begin{quote}\small Preprint, 2026-12-20. Own-video adjudication is by a declared LLM visual judge, followed by blind human review by the authors: the review was blind to signal values and LLM judgments. Quantitative human metrics are recomputed from the preserved human labels (Gustavo Moreira, all 593 items); no inter-rater agreement statistic is claimed. Samples are suspect-plus-control enriched, not population-random. The frozen, blinded package and preserved human responses are released with the reproduction package for independent checking.\end{quote}

\begin{abstract}
Promptable concept segmentation models such as SAM 3 can return geometrically precise masks for semantically wrong concepts: a poster person segmented as \texttt{person}, a statue, a reflection. CAFE established this dissociation in controlled benchmarks; we address the operational counterpart --- datasets these models have already produced. Re-querying the frozen generator with explicit confusable concepts yields a per-instance semantic competition margin (target score minus best confusable score on the same region) that ranks semantic errors far better than the model's own confidence. For \texttt{person} against {poster, statue, reflection, mannequin}, margin AUC is 0.933 in London (generator score 0.417, worse than chance), replicated without tuning in Brno (0.926 vs.\ 0.694; precision@10 1.00 vs.\ 0.20), and 0.875 on the full retail population. Negative margin occurred in 16/44 LLM-adjudicated errors and 0/251 real annotations (London+Brno). Blind human review by the authors, with metrics recomputed from the preserved labels for all 473 items behind these numbers, reproduces or exceeds them (margin AUC 0.939 in Brno; trigger precision 24/26 = 0.92, so the point criterion $\geq$0.90 passes but statistical superiority over 0.90 is not demonstrated). At the same review budget, the margin queue beats a DINO embedding kNN queue, the generator score, and random in every scope. On CAFE's human ground truth, an oracle competitor reaches AUC 0.904, while generic competitors fall below the generator score (0.739 vs.\ 0.865): the competitor must be an error hypothesis, not a guess. The validated contribution is restricted to \texttt{person} and, under a frozen protocol, \texttt{car} (AUC 0.846); \texttt{bicycle} and \texttt{bench} fail their gates. No inter-rater agreement statistic is claimed; the blinded 593-item package is released for independent checking.
\end{abstract}
\section{Introduction}

Open-vocabulary segmentation has turned dataset production into a function call: name a concept, receive masks for every instance. The failure mode that matters for the resulting dataset is no longer primarily geometric. Masks are often tight, complete, and wrong --- they delineate a printed figure, a mannequin, a reflection, with the same confidence as a real person. CAFE (Liang et al., 2026) demonstrated this dissociation under controlled counterfactual manipulation and named its categories. What CAFE does not provide is a way to audit a concrete, already-produced dataset: given ten thousand annotations, which ones should a reviewer look at first?

The obvious signals fail. Deterministic geometric flags (tiny, nested, overlapping annotations) barely enrich semantic error: in a blind London sample, suspect precision was 0.121 against a control error rate of 0.078. The generator's own score can be anti-correlated with correctness, because representations fire exactly on the wrong regions: for \texttt{person} in London, score AUC was 0.417, below chance. A generic vision-language judge over crops also failed under a frozen protocol (Molmo3-4B: NO-precision 0.222, false-alarm rate 0.428 on real annotations). An independent open-vocabulary detector (OWLv2) recovered omissions only at thresholds where added precision was approximately zero (0.5\% at score $\geq$ 0.05).

Our observation is that the generator itself knows the alternative explanation; it was simply never asked. If a region annotated \texttt{person} is in fact a poster, then querying the same frozen model with \texttt{poster} on that region should score competitively. The margin between the target concept and the best confusable concept is thus a training-free, deterministic, per-instance audit signal with a named explanation: \textit{this annotation scores higher as X than as Y}.

Contributions:
\begin{enumerate}
\item \textbf{Post-hoc semantic auditing of PCS datasets.} We formulate auditing of open-vocabulary segmentation datasets --- where the label is a natural-language concept and the typical error is ontological (representation vs. referent) --- as ranking instances by a confusable-concept margin, with precision at a review budget as the primary metric and abstention as part of the operation.
\item \textbf{Empirical validation with replication and domain transfer, for \texttt{person}.} Discovery in London, pre-declared replication in Brno with frozen competitors, and frozen-protocol evaluation in retail, industrial, and agricultural video. The multi-class general gain was not significant and is reported as such; under a frozen protocol \texttt{car} also passes its gate while \texttt{bicycle} and \texttt{bench} fail theirs (\S5), and no claim is made beyond the classes and competitor sets tested.
\item \textbf{Failure analysis of complementary signals.} Dense DINO embeddings complement the margin in urban scenes (+0.042 AUC, CI excluding zero) but fail to generalize: they invert on the enriched retail sample (AUC 0.328) and are uninformative on the full retail population (0.565) when errors are frequent and self-consistent (mannequins). The combination is exploratory, not a general advance; tiling (SAHI), an independent detector (OWLv2), and a VLM crop judge each fail in measured, distinct ways.
\item \textbf{Geometry-preserving correction.} Semantic correction should relabel and keep the mask; re-segmentation with the confusable prompt segments the support (the whole poster), not the figure.
\end{enumerate}
We do not claim discovery of the mask-right/concept-wrong phenomenon (CAFE), of confusable prompts as diagnostics (FG-OVD, CAFE) or as training signal (SAM 3 hard negatives), of training-free concept competition for inference (CoCo-SAM3), or of score-based label-error ranking (Confident Learning, ObjectLab, REC\checkmark{}D). Our claim is the combination, demonstrated: auditing produced PCS datasets by explicit error hypotheses, at marginal cost, with honest limits.

\section{Related work}

\textbf{Semantic factuality of segmentation.} CAFE (arXiv:2605.09591, May 2026) pairs counterfactual images preserving the target mask while manipulating attributes, showing precise masks for invalid prompts across Superficial Mimicry, Context Conflict, and Ontological Conflict; its CAFE-SAM3 variant verifies agentically with an external VLM (cgF1 38.5 $\rightarrow$ 63.3). We cite CAFE as establishing the problem; our contribution is operational and dataset-side: a scalar margin from the frozen generator itself, no external VLM, ranking instances of a natural dataset for review.

\textbf{Confusable concepts in open-vocabulary models.} FG-OVD (Bianchi et al., CVPR 2024) evaluates detectors against attribute-substituted negative captions. SAM 3 (Carion et al., arXiv:2511.16719) trains with hard negatives at scale and measures absent-concept rejection on SA-Co/Gold at image level. CoCo-SAM3 (arXiv:2604.19648) resolves concept conflict pixel-wise to produce a better joint segmentation. We differ from each: negatives are ontologically distinct error hypotheses on the same instance, not attribute variants; the audit is per-instance on a produced dataset, not image-level rejection; and we preserve the original annotation, treating conflict as evidence rather than resolving it away.

\textbf{Label-error detection and dataset auditing.} Confident Learning (Northcutt et al., 2019) founded score-based pruning and ranking; ObjectLab extends it to detection with overlooked/badloc/swap scores from cross-validated predictions; REC\checkmark{}D (arXiv:2508.06556) closes the loop to crowd correction and shows current methods still miss up to 66\% of real errors. Training-free corruption detection (Sieberichs et al., arXiv:2606.10666) audits detection datasets in embedding space, finding semantic errors exposed and positional errors not. Label-error detection for segmentation (Penquitt et al., arXiv:2508.17930) trains an error detector on synthetic corruptions. Our setting differs in the artifact (PCS datasets, natural-language concepts), the signal (explicit semantic competition vs. neighborhood consistency or a trained auditor), and the regime (no training, no folds, explanation included).

\textbf{Pseudo-label refinement.} Filtering noisy pseudo-labels before student training is established consensus. We deliberately avoid the term as a contribution: the dataset is the final product, and we output a suspicion ranking with explanations, not rewritten labels for training.

\section{Method}

\textbf{Setting.} A dataset produced by promptable concept segmentation: frames, annotations with masks, a target concept per annotation, and generator scores. Originals are never modified; auditing produces proposals.

\textbf{Semantic contract.} For each target concept, a set of confusable concepts is declared before measurement: what the annotation might actually be in this domain (for \texttt{person}: poster, statue, reflection, mannequin). Competitors are error hypotheses, not other dataset classes. Formalizing agent-generated contracts is future work; competitor-set sensitivity is measured in \S5.

\textbf{Margin.} The frozen generator is queried once per competitor concept per frame. A detection matches an annotation region if IoU $\geq$ 0.5 or its center lies inside the annotation box (frozen after ablation; stricter rules only lose true errors where the competitor detection contains the whole figure). The concept score on a region is the maximum matching detection score; unmatched competitors are censored below the measurement threshold (0.02), not measured zeros, and conclusions are insensitive to the censoring floor ($\Delta$AUC $\leq$ 0.017). The margin is

\[ \mathrm{margin} = \mathrm{score}(\mathrm{target}) - \max_{\mathrm{competitors}} \mathrm{score}(\mathrm{competitor}). \]

Annotations are ranked by ascending margin. The flag rule is unambiguous: \textbf{margin < 0 is the investigation flag; margin $\geq$ 0 is abstention}, including exactly zero --- a tie is no evidence that the competitor wins, so the method makes no claim. On scores, three layers must be distinguished. (i) Internally, SAM 3 has separate localization logits (\texttt{pred\_logits}, per query) and a concept-presence logit (\texttt{presence\_logit\_dec}, per concept and frame); the combined score is the product of their sigmoids. (ii) The Hugging Face processor API used in the experiments reported here exposes only that combined score (measured by probe: outputs are boxes, scores, masks, mask logits; no separate presence/localization values), so every margin in this paper uses the combined score. (iii) Our production engine (PR \#140) exports the separate factors per annotation in the dataset manifest (\texttt{localization\_score}, \texttt{concept\_presence\_score}, \texttt{combined\_score}); a margin built from separated factors is therefore possible in production but has not been measured in these experiments; a separated-factor margin is future work.

\textbf{Complementary embedding signal (optional, gated).} Dense DINOv2-small features aggregated by mask, scored by mean cosine similarity to k nearest neighbors within class, with temporal exclusion ($\pm$5 frames) so the same trajectory is not its own neighbor. Combined with the margin by within-city percentile-rank averaging. Section 6 shows why this signal must be domain-gated and never blindly averaged.

\textbf{Correction operations.} Under a negative-margin trigger there are two distinct operations, and they are not interchangeable. \textit{Removal} deletes a false positive: the annotation should not exist in the dataset at all (a mannequin in a \texttt{person} dataset whose contract excludes representations). \textit{Relabeling} changes the class while preserving the original mask, and is only valid when the preserved mask actually delineates the new class --- the mask of a printed figure is not, in general, the mask of the whole poster, so relabeling \texttt{person}$\rightarrow$\texttt{poster} with the figure mask would create a geometrically wrong \texttt{poster} annotation. Which operation applies is decided by the semantic contract (does the dataset want the confusable class, and does this mask delineate it?), not by the margin. Re-segmentation is evaluated as an alternative and rejected as the default semantic correction (\S7).

\section{Experimental setup}

Datasets are blind production runs: London (900 frames, 1920$\times$1080, 16,466 annotations, 8 classes), Brno (900 frames, 1280$\times$720, 13,579 annotations), Bristol (900 frames, 5,023 \texttt{person} annotations), plus retail/industrial/agricultural public licensed video for domain transfer (144 frames, 491 \texttt{person} annotations). Adjudication is by a declared LLM visual judge, blind to signal values, with real/error/unsure categories; unsure items are excluded from AUCs and reported. Samples are suspect-plus-control enriched; AUC and precision@k therefore compare signals, and do not estimate production queue precision. To make this checkable we froze a blinded human-validation package before human review (593 items: 473 re-adjudication items covering every LLM-judged annotation behind the headline numbers, plus 120 independently sampled items; pre-declared ontology with explicit unsure; pre-declared quantitative gates Brno margin AUC $\geq$ 0.85, $\Delta$AUC temporal-block CI excluding zero, and trigger precision $\geq$ 0.90). The authors performed the human review blind to signal, stratum, and arm; the preserved labels (Gustavo Moreira, all 593 items) are the basis for the quantitative human metrics reported alongside the LLM's. No inter-rater agreement statistic is claimed. The package and preserved responses are released for independent checking. Protocols and gates were frozen before the replication and domain-transfer runs; negative results are reported at the same size as positives. All runs cost US\$0 in new spend (prepaid compute); raw predictions were preserved.

\section{Results: the margin}
\begin{figure}[t]\centering\includegraphics[width=\textwidth]{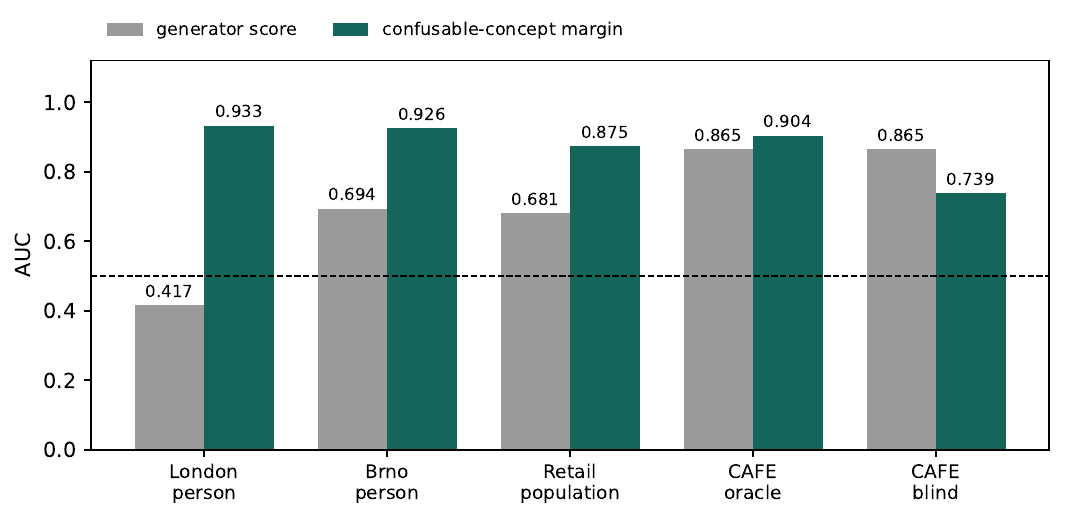}
\caption{Margin vs.\ generator-score AUC. London/Brno/retail use declared LLM adjudication, followed by blind human review by the authors; CAFE uses human ground truth. Blind CAFE competitors, generated without a domain contract, underperform the generator score.}
\label{fig:auc}\end{figure}
\begin{table}[t]\centering\small
\begin{tabular}{lccc}\toprule
Setting & Margin AUC & Score AUC & Negative margin (errors/real)\\\midrule
London \texttt{person} & 0.933 & 0.417 & ---\\
Brno \texttt{person} (replication) & 0.926 & 0.694 & 15/39, 0/227\\
London+Brno re-measured & 0.914 & --- & 16/44, 0/251\\
Retail population (n=144) & 0.875 & 0.681 & 9/15, 0/126\\
CAFE oracle (600 pairs) & 0.904 & 0.865 & 497/600, 101/600 factual\\
CAFE blind (600 pairs) & 0.739 & 0.865 & 269/600, 154/600 factual\\
\bottomrule\end{tabular}
\caption{Canonical numbers. Own-video adjudication is LLM-based, followed by blind human review by the authors; CAFE prevalence is constructed at 50\% and is not production-queue precision.}
\label{tab:canonical}\end{table}

\textbf{Geometric flags and raw score fail.} London suspect precision 0.121 vs. control error 0.078. Bristol combined-score AUC within suspects 0.61; no threshold is supported.

\textbf{Discovery (London, development).} Across classes, margin AUC 0.6228 vs. generator 0.6018, difference CI including zero: no general gain. The signal is per class$\times$competitor pair. For \texttt{person} (24 real / 5 error), margin AUC \textbf{0.9333} vs. generator \textbf{0.4167}; precision@10 0.50 vs. 0.10. \texttt{trash can} failed by vocabulary (\texttt{mailbox} scored 0.000 on British red post boxes; the right competitor is likely "post box"), and \texttt{traffic light} lost to \texttt{street lamp} capturing the pole. Competitor naming is part of the method, not a detail.

\textbf{Replication (Brno, pre-declared gate).} Frozen competitors, no tuning: margin AUC \textbf{0.926} (gate $\geq$ 0.80), 39 decided errors (gate $\geq$ 15), precision@10 \textbf{1.00} vs. 0.20, paired bootstrap CI for AUC difference [+0.146, +0.321]. Negative margin: 15/39 errors, 0/227 real. Re-measurement at a lower threshold (0.02) gives London 0.925 / Brno 0.927 / combined 0.914, negative margin 16/44 errors and 0/251 real.

\textbf{Blind human review.} The preserved human labels cover all 593 items (461 real / 65 error / 67 unsure; unsure 12.7\% on the re-adjudication arm vs.\ the LLM's 7.8\%). LLM$\times$human agreement on the 473 re-adjudication items is 82.0\% (kappa 0.523), but 96.4\% (375/389) on items both decided: disagreement is dominated by asymmetric abstention. From human labels alone (decided items): margin AUC \textbf{0.939} in Brno (42 errors / 219 real; score 0.700; P@10 1.00), \textbf{0.932} London+Brno (45/245; score 0.695; $\Delta$AUC temporal-block 95\% CI [+0.129, +0.301]), \textbf{0.881} retail (13/110; score 0.722; block CI for $\Delta$AUC includes zero), 0.885 in London on only 3 human errors. The pre-declared quantitative gates pass as point criteria (Brno AUC $\geq$ 0.85; $\Delta$AUC block CI excluding zero; trigger precision $\geq$ 0.90) --- but the trigger gate is a point estimate on 26 flags: 24/26 = 0.923 has an exact one-sided 95\% lower bound of 0.777 under independence (two-sided Clopper--Pearson 95\% CI [0.749, 0.991]; exact one-sided p = 0.51 against precision $\leq$ 0.90), so statistical superiority over 0.90 is not demonstrated. Independence is itself optimistic: the 26 flags span only 19 frames, with 8 of the 9 retail flags in a single frame; a frame-cluster bootstrap (20,000 resamples) puts the one-sided 95\% percentile at 0.846, still below 0.90. Trajectory identifiers are not saved in the benchmark data, so frame is the finest grouping available. Counting every human unsure as error lowers margin AUC to 0.848 Brno / 0.854 London+Brno / 0.786 retail. On the 120 independently sampled items (no margin computed yet, by protocol), human error prevalence is 7/120 = 5.8\% (Wilson 95\% CI [2.9\%, 11.6\%]). Visual inspection of the worst disagreements shows borderline shop-window/poster/mannequin items plus clear LLM errors and questionable human labels in both directions; neither judge is treated as gold. This establishes that the headline numbers are not an artifact of the LLM judge; because the human review was performed by the authors, it does not establish independence from the hypothesis, and no inter-rater agreement statistic is claimed.

\textbf{Ablation.} Re-measuring \texttt{person} alone adds nothing (combined AUC 0.684 vs. generator 0.668): the gain is the competition. \texttt{poster} alone preserves 82\% of the gain in Brno but 23\% in London, where statue and reflection separate. The minimum set tying the full set in both cities is poster+statue+reflection; mannequin contributes nothing measurable in urban scenes (it dominates in retail, \S6). There is no universal competitor per class; the error depends on visual context.

\textbf{Review budget: what the queue buys.} Precision at fixed review budgets (decided items only; frame-block bootstrap 95\% CIs; score = re-queried \texttt{person} score, low first; random = prevalence expectation). Urban samples are suspect-plus-control enriched (prevalence $\approx$ 0.15), so urban precision compares signals and does not estimate production-queue precision; retail is the full adjudicated population (prevalence 0.106), and its frame-block CIs are wide because errors concentrate in few frames. Brno (n=266, 39 errors): P@50 margin 0.64 [0.40, 0.80] vs.\ score 0.24; P@100 0.35 [0.23, 0.50] vs.\ 0.25; P@200 0.20 vs.\ 0.19; reviews to capture 50\%/80\% of errors: margin 24/50, score 79/138, random (expected) 133/213. London+Brno (n=295, 44 errors): P@50 0.64 [0.44, 0.80] vs.\ 0.24; P@100 0.38 [0.25, 0.52] vs.\ 0.25; P@200 0.22 vs.\ 0.19; capture 29/70 vs.\ 85/178 vs.\ 148/236. Retail population (n=141, 15 errors): P@50 0.24 [0.00, 0.70] vs.\ 0.20; P@100 0.14 vs.\ 0.14; capture 8/13 vs.\ 42/67 vs.\ 70/113. At a 50-review budget in Brno the margin queue contains 32/39 errors (recall 0.82) against 12/39 for score ranking and $\approx$7 expected at random. Marginal compute cost is measured: re-querying 5 concepts cost 146.4 s of L4 GPU for 227 urban frames (0.65 s/frame, 0.45 s per audited annotation) and 0.595 s/frame in the domain run; the original annotation already exists, so this is the entire added cost per audit. Human savings are expressed in reviews avoided rather than minutes, since per-item review time was not measured. A head-to-head against the embedding-corruption-detection family on the same queues, same review budget, and same preserved human labels follows; ObjectLab remains not run, for a stated reason.

\textbf{Head-to-head at the same budget, human labels.} Decided items only; DINO signal = mean cosine similarity to the 10 nearest neighbors (dense mask-aggregated urban, mask-aggregated retail; low = suspicious), i.e.\ the training-free embedding-corruption-detection family of Sieberichs et al.\ as implementable from saved scores --- not an exact SimiFeat reproduction. Random = prevalence expectation.
\begin{table}[t]\centering\small
\begin{tabular}{llccccc}\toprule
Scope (decided, errors) & Queue & AUC & @50 & @100 & \multicolumn{2}{c}{Reviews to 50\%/80\%}\\\midrule
Brno (261, 42) & margin & 0.939 & 33 (0.66) & 39 (0.39) & 25 & 52\\
 & DINO kNN & 0.865 & 24 (0.48) & 35 (0.35) & 35 & 86\\
 & generator score & 0.700 & 13 (0.26) & 28 (0.28) & 78 & 135\\
 & random (exp.) & 0.500 & 8.0 (0.16) & 16.1 (0.16) & 130 & 209\\\midrule
London+Brno (290, 45) & margin & 0.932 & 33 (0.66) & 41 (0.41) & 30 & 54\\
 & DINO kNN & 0.845 & 24 (0.48) & 34 (0.34) & 46 & 104\\
 & generator score & 0.695 & 12 (0.24) & 29 (0.29) & 87 & 154\\
 & random (exp.) & 0.500 & 7.8 (0.16) & 15.5 (0.16) & 145 & 232\\\midrule
Retail (123, 13) & margin & 0.881 & 10 (0.20) & 13 (0.13) & 8 & 54\\
 & DINO kNN & 0.508 & 4 (0.08) & 12 (0.12) & 69 & 93\\
 & generator score & 0.722 & 9 (0.18) & 13 (0.13) & 35 & 58\\
 & random (exp.) & 0.500 & 5.3 (0.11) & 10.6 (0.11) & 62 & 98\\
\bottomrule\end{tabular}
\caption{Head-to-head review queues at the same budget on the same preserved human labels (decided items). @50/@100 = errors found (precision).}
\label{tab:headtohead}\end{table}
The margin queue dominates at both budgets in every scope. The embedding queue is the strongest competitor in urban scenes and worse than random at P@50 in retail (4 errors vs.\ 5.3 expected; AUC 0.508 on human-decided items, vs.\ 0.565 on the full LLM-adjudicated retail population in \S6 --- different labels and population), consistent with the mannequin-cluster failure. ObjectLab was not run and is not approximated: its overlooked/badloc/swap scores require out-of-sample predictions from a detector trained in cross-validation folds, no such predictions are saved, training folds is not an offline step, and in this single-class (\texttt{person}) audit the swap score is undefined. A faithful ObjectLab comparison, external human validation by researchers who are not the authors, and additional classes were tested under a frozen protocol, with only car passing its gate.

\textbf{Controls: the competitor must be on the region, and set size matters.} Permuting the best-competitor score across items within each set (same marginal distribution, wrong region; 2,000 permutations) collapses the margin: median permuted AUC 0.647 in Brno (95\% interval [0.594, 0.707]) vs.\ 0.927 real, 0.633 vs.\ 0.914 pooled, 0.610 vs.\ 0.875 retail. The gain is not an artifact of subtracting a noisy score; competitor evidence must come from the same region. Competitor score alone (high = error) already reaches AUC 0.872 Brno / 0.851 retail, and the margin adds target-side normalization on top. Across all 15 non-empty competitor subsets, mean AUC rises with set size --- Brno 0.79 (1 competitor) $\rightarrow$ 0.86 (2) $\rightarrow$ 0.91 (3) $\rightarrow$ 0.927 (4); retail 0.74 $\rightarrow$ 0.80 $\rightarrow$ 0.84 $\rightarrow$ 0.875 --- but identity dominates size: single-competitor AUC ranges from \texttt{mannequin} 0.70 urban / 0.88 retail to \texttt{reflection} 0.87 urban / 0.57 retail. Competitor sets chosen by independent people were not run and remain pending; synonym competitors were run under a frozen protocol.

\textbf{Blind spot.} The highest-margin errors are flat graphic symbols --- pedestrian-crossing pictograms, figures on signage --- where \texttt{person} fires confidently and no competitor names the representation. A pictogram/sign competitor is future work.

\textbf{Calibration does not help (E10, frozen protocol).} Scores from different prompts need not share a scale (CoCo-SAM3), so we pre-declared two normalizations --- per-concept z-score and empirical-percentile margins, reference distributions fit on London only --- and evaluated out of development. Both lose to the raw margin: Brno z AUC 0.888 vs. 0.927 (paired $\Delta$ CI [-0.061, -0.020]), percentile 0.780 ($\Delta$ [-0.227, -0.077]); retail z 0.862 vs. 0.875, percentile 0.746. Worse, normalization destroys the trigger: normalized margin < 0 flags 83--195 real annotations where the raw flag flags 0, because the raw zero carries meaning --- the competitor beats the target in the same combined score --- that normalization erases. By the pre-declared adoption criterion, calibration does not enter the method. Competitor-set sensitivity confirms there is no universal set: \texttt{mannequin} is useless in urban scenes and decisive in retail (AUC 0.713 $\rightarrow$ 0.875), while \texttt{reflection} helps urban and hurts retail. Censoring of unmatched competitors (< 0.02) is immaterial: AUC and trigger counts are unchanged across floors 0/0.01/0.02, and exact-zero margins never occurred. Synonym competition was run under a frozen protocol (\S5): ranking preserved, trigger recall reduced.

\textbf{External benchmark (CAFE, oracle vs. blind, executed).} To test the margin outside our videos we froze a two-arm protocol on CAFE (Liang et al., 2026; 2,146 counterfactual pairs, human ground truth) before downloading the dataset or inspecting any pair, then executed it on a stratified sample of 600 pairs (Superficial Mimicry 310, Context Conflict 166, Ontological Conflict 124) with the frozen SAM 3 at threshold 0.02. Each pair yields a factual audit item (claimed = valid prompt) and an error item (claimed = misleading prompt) on the same region. In the \textit{oracle} arm the competitor is the benchmark's own paired prompt --- a ceiling on the mechanism, with the declared degeneracy that oracle margins are antisymmetric within a pair. Two distinct quantities must not be conflated (an earlier draft conflated them): the reported oracle AUC is the conventional ROC-AUC over all error$\times$factual item pairs, while within-pair sign accuracy --- the fraction of pairs where the valid prompt outscores the misleading one --- is 497/600 = 0.828 (2 ties). The AUC (0.904) is higher because it also compares items across pairs. In the \textit{blind} arm competitors (four per concept, 491 claimed concepts) were generated from the claimed concept alone, without image or pair knowledge, frozen and hashed before inference --- the arm that measures audit utility without a domain contract. The oracle arm passes its pre-declared gate: margin AUC \textbf{0.904} (95\% CI [0.880, 0.926]) vs. generator-score AUC 0.865, difference +0.039 with pair-bootstrap CI [+0.031, +0.048]; negative margin flags 497/600 errors against 101/600 factual items (constructed 50\% prevalence; not a production-queue precision). The blind arm does \textbf{not} pass as superiority: margin AUC \textbf{0.739} [0.708, 0.769] clears the absolute 0.60 threshold but is significantly \textit{worse} than the generator score (difference -0.126, CI [-0.152, -0.100]); negative margin flags 269/600 errors against 154/600 factual items. By regime, oracle separation is near-perfect in Context Conflict (0.996) and Superficial Mimicry (0.986) and collapses in Ontological Conflict (\textbf{0.292}, worse than chance, mirroring SAM 3's negative cgF1 there), where statues and sculptures score as living people while the factual prompt is censored. The oracle--blind gap (0.904 $\rightarrow$ 0.739) is the measured cost of not knowing the competitor: generic competitors generated per isolated concept are not error hypotheses. This is external validity for the mechanism and a measured limit of generic competitor generation; it does not sustain an external-audit claim without a domain semantic contract, and our validated claim remains restricted to \texttt{person} with declared competitors. Access is ungated; annotations are CC BY 4.0 and the toolkit MIT, but images derive in part from SA-Co/Gold under SA-1B non-commercial research terms, so the evaluation is research-only, kept separate from the commercial product, and no CAFE images are redistributed.

\textbf{Additional classes and synonyms (frozen protocol, executed).} \texttt{dog} and \texttt{chair} do not occur in our datasets, so we tested the classes with real data and plausible semantic error --- \texttt{car}, \texttt{bicycle}, \texttt{bench} --- on a population-random sample (660 items, London+Brno, seed frozen; competitors declared before any query: car vs. {van, truck, bus, reflection}, bicycle vs. {motorcycle, scooter, tricycle, reflection}, bench vs. {chair, sofa, wall, planter}; blind LLM adjudication, 472 real / 93 error / 95 unsure; blinded human package released). Pre-declared per-class gate: AUC $\geq$ 0.75 and $\Delta$AUC frame-block CI excluding zero. \texttt{car} passes: margin AUC \textbf{0.846} vs. score 0.618, $\Delta$ CI [+0.113, +0.346], P@10 0.90 on a population sample, negative margin 8/31 errors and 1/174 real; \texttt{van} is the top competitor on 23/31 errors. \texttt{bicycle} (0.750 vs. 0.686, $\Delta$ CI [-0.004, +0.136]) and \texttt{bench} (0.704 vs. 0.598, $\Delta$ CI [+0.035, +0.184]) do not pass: point gains over score, but the gate fails --- pictogram/representation bicycles and chair/planter benches still score high as the target. Visual inspection of the worst cases matches: false suspects are taxi/MPV-like real cars captured by \texttt{van} and real benches captured by \texttt{chair}; missed errors are borderline van-MPVs, bicycle pictograms, and chair-like benches. Synonym competitors for \texttt{person} ({advertising poster, sculpture, mirror reflection, display dummy}, same 329 London+Brno items) preserve the ranking: AUC \textbf{0.886} vs. 0.913 original (drop 0.027, within the pre-declared $\leq$0.03 gate; $\Delta$ CI [-0.075, +0.021]), but trigger recall falls (negative margin 10/44 errors, 0/251 real, vs. 16/44 original): wording matters moderately, and the original names remain better. Statistically, the observed drop of 0.027 meets the pre-declared point gate ($\leq$0.03) but the $\Delta$AUC 95\% CI [$-$0.075, +0.021] admits degradation as large as 0.075, so formal non-inferiority of synonym competitors is not demonstrated; robustness to wording is promising, not conclusive. Trigger safety also varies by class and must not be generalized from \texttt{person}: of the negative-margin flags, \texttt{car} flagged 8 errors and 1 real (8/9), \texttt{bicycle} 1 error and 1 real (1/2), and \texttt{bench} only 2 errors against 3 real annotations (2/5) --- for \texttt{bench} the flag is closer to a coin flip than to the \texttt{person} trigger (24/26, \S7), so a negative margin is an investigation flag whose precision is a per-class$\times$contract quantity to be measured, never a class-independent safety guarantee. The validated claim therefore extends to \texttt{car} under its declared contract, not to classes in general.

\textbf{Omissions are a different problem.} In 40 London audit frames, 69 clear omissions ($\approx$8.0\% of visible instances, a floor), 81\% scale (distant crowd) vs. 19\% semantic. The margin audits what was annotated; it does not recover what was missed (\S6).

\section{Failure analysis: complementary and alternative signals}
\begin{figure}[t]\centering\includegraphics[width=\textwidth]{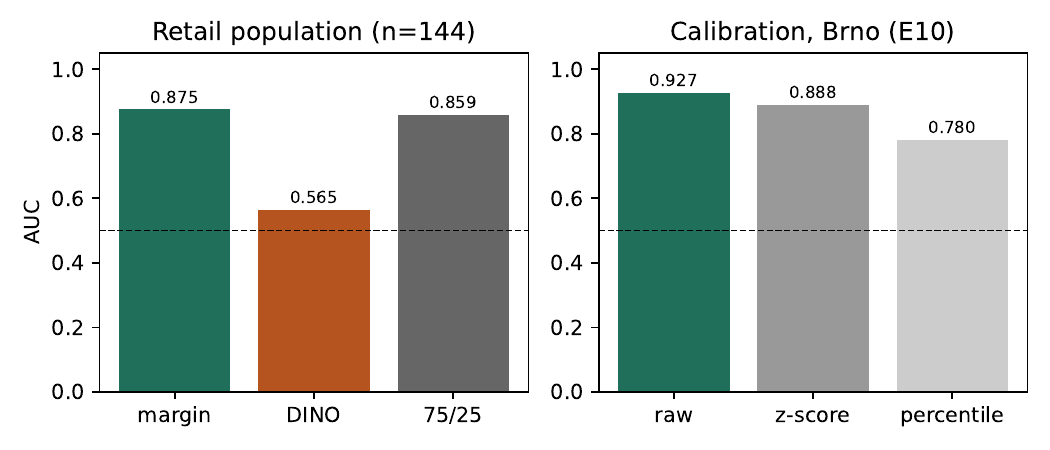}
\caption{Left: dense-embedding signal is uninformative on the full retail population. Right: reference-distribution calibration (E10) loses to the raw margin in Brno.}
\label{fig:failure}\end{figure}
\begin{table}[t]\centering\small
\begin{tabular}{lcccc}\toprule
E09 arm & Retail mAP50-95 & Retail recall & Urban mAP50-95 & Urban repr.\ FP\\\midrule
A original & 0.108$\pm$0.015 & 0.222 & 0.438 & 5/4/3 of 14\\
B minus margin$<$0 & 0.106$\pm$0.018 & 0.193 & 0.438 & 3/2/2 of 14\\
C minus adjudicated & 0.105$\pm$0.009 & 0.212 & 0.435 & 3/2/3 of 14\\
D minus random & 0.104$\pm$0.014 & 0.196 & 0.438 & 3/3/4 of 14\\
\bottomrule\end{tabular}
\caption{Downstream E09 (YOLO11n, 3 seeds/arm): no gain distinguishable from seed noise; directional in-domain representation-FP reduction only.}
\label{tab:e09}\end{table}

\textbf{Dense embeddings complement in urban scenes, then fail to generalize.} DINOv2-small dense features aggregated by mask reach AUC 0.896--0.931 in Brno, 0.708 in London (n=29), at 0.045 s/frame in one pass. Combined 50/50 with the margin: AUC 0.956 vs. 0.914, gain +0.042 with paired CI [+0.012, +0.076] and frame-cluster CI [+0.008, +0.083]; top-20 overlap is only 6, union catches 25/44 errors vs. 19. But the combination does not generalize. In the frozen domain run, the enriched retail sample (20 real / 20 error / 20 unsure) inverted DINO (AUC \textbf{0.328}) with margin at 0.910. Recomputed on the full retail population with final adjudication of all 144 items (126 real / 15 error / 3 unsure), the honest population numbers are: margin AUC \textbf{0.875} (CI [0.72, 1.00], precision@10 1.00, precision@20 0.60, negative margin 9/15 errors and 0/126 real), DINO AUC \textbf{0.565} (CI [0.40, 0.71] --- uninformative), stored 75/25 combination AUC \textbf{0.859}, generator score 0.681. The enriched-sample AUCs are superseded by these population values and should not be cited. Frequent mannequins form their own consistent cluster, so neighborhood similarity rewards the error. Industrial is directionally positive with only 4 errors; agriculture has no errors and no false alarms. Conclusion: the DINO combination is an exploratory urban result with a measured generalization failure; embeddings are evidence propagators behind a domain/population gate, not universal anomaly detectors, and no combined recipe is claimed as a general advance. Contrastive prototypes from confirmed negative-margin seeds help in Brno only after seed cost is counted (tie at equal total budget); pure propagation never beats the margin; single-seed propagation collapses and must abstain. Rare classes (e.g., motorcycle, n=22 in 9 frames) have no neighbor population and must abstain.

\textbf{Alternative signals (detail in Appendix A).} Tiling (SAHI) recovers 6/56 scale omissions by identity at 38.6 weighted false positives and stays shadow-mode; an independent detector (OWLv2) recovers omissions only at $\approx$0 added precision; a VLM crop judge (Molmo3) fails its frozen gates. Each fails in a measured, distinct way; none is part of the method.

\section{Geometry-preserving correction}

Under a negative-margin trigger, 26 annotations are flagged across London+Brno and retail. LLM adjudication called 25 errors and 1 unsure, and an earlier draft reported this as 26/26 corrected with zero damage; blind human review does not sustain that form: \textbf{24/26 confirmed errors, 1 annotation the preserved human labels call real} (retail, margin -0.086, genuinely ambiguous on visual inspection), \textbf{1 unsure} --- trigger precision 24/26 = 0.923 counting unsure as unconfirmed (London+Brno 16/17 with 0 real; retail 8/9), trigger recall 24/58 = 41\% of human errors. The precision estimate carries considerable uncertainty: exact one-sided 95\% lower bound 0.777 under independence (frame-cluster bootstrap one-sided 95\% percentile 0.846; 26 flags in 19 frames), so the $\geq$0.90 point criterion passes while statistical superiority over 0.90 does not (\S5). The trigger is a high-precision investigation flag, not a zero-risk automatic editor. Forced application to real controls would damage 17/17: safety comes from the margin and abstention, not the operation. Removal and relabeling must be separated: removal deletes a false positive that should not exist under the contract; relabeling preserves the mask and is valid only when that mask delineates the new class --- a printed figure's mask is not the poster's mask. Re-segmenting with the competitor text prompt destroys geometry --- median IoU 0.379 against the original mask, area 2.64$\times$ --- because \texttt{poster} segments the whole panel, not the figure. Visual prompts preserve the instance (IoU $\approx$ 0.93--0.96) without correcting its class. Semantic and geometric correction are separate operations; re-segmentation is only an optional geometry refresh.

\textbf{Downstream training effect (E09, frozen protocol, negative).} Does removing flagged annotations improve a detector trained on the dataset? We trained YOLO11n (COCO-pretrained, 25 epochs, 3 seeds per arm) on London+Brno frames 0--699 (11,050 \texttt{person} boxes) in four arms: A original; B minus 128 negative-margin annotations (1.16\% of training; among 228 adjudicated training items B contained 9 errors and 0 real/unsure); C minus 30 known adjudicated errors; D minus 128 random annotations. On held-out urban frames, B tied A in mAP50-95 (0.438 vs. 0.438), AP50 0.717 vs. 0.714, recall 0.654 vs. 0.659, and produced fewer representation false positives in all three seeds (2/2/3 vs. 5/4/3 of 14 adjudicated representations) --- directionally favorable, n too small for an effect claim. On the adversarial retail test (48 frames, 126 real + 15 representations), no arm distinguished itself: mAP50-95 A 0.108$\pm$0.015, B 0.106$\pm$0.018, C 0.105$\pm$0.009, D 0.104$\pm$0.014, with paired B-A differences changing sign across seeds; representation false positives were already at the floor (0--2 of 15 in any arm). In this design, Contrast refinement does not produce a downstream gain distinguishable from seed noise, and we do not claim one. The proven value remains precise semantic correction of the dataset itself (\S7) plus a directional in-domain reduction in representation false positives at no measured mAP cost. A decisive downstream test needs frequent in-domain contamination in training, a larger adversarial test ($\geq$100 adjudicated representations), or removal of the investigated positive-margin queue as well --- future work.

\section{Discussion: when does semantic competition work?}

The results above support a hypothesis broader than the original \texttt{person} finding, and we state it as the central interpretive claim of this paper: \textbf{the efficacy of semantic competition depends on the correspondence between the declared competitors and the dominant error mechanisms in the domain.} The margin is not a generic error detector; it is a measurement of a named alternative explanation. Where the competitor set names the mechanism that actually produces the errors, the signal is strong; where it does not, the same computation is weak or misleading. Every setting we measured is consistent with this reading:
\begin{itemize}
\item \textbf{\texttt{person} (AUC 0.933 London, 0.926 Brno replication, 0.875 retail; human labels 0.939/0.932/0.881).} The dominant error is ontological --- representations (poster, statue, reflection, mannequin) segmented as referents --- and the competitor set names exactly those mechanisms. Even here the correspondence is domain-specific: \texttt{mannequin} contributes nothing measurable in urban scenes and is decisive in retail, while \texttt{reflection} helps urban and hurts retail (\S5). There is no universal competitor per class because the error mechanism, not the class, is what must be named.
\item \textbf{\texttt{car} (AUC 0.846 vs.\ score 0.618, population-random sample, gate passed).} The dominant error is confusion between vehicle categories, and \texttt{van} alone is the top competitor on 23/31 errors. This is the first evidence that the contribution is not restricted to \texttt{person} --- and, notably, it comes from a population-random sample rather than an enriched suspect-plus-control mixture, which removes one of the methodological limitations of the urban \texttt{person} numbers.
\item \textbf{\texttt{bicycle} (0.750 vs.\ 0.686, gate failed: $\Delta$AUC CI includes zero).} A substantial share of the errors are pictograms and representations, which the declared competitors \{motorcycle, scooter, tricycle, reflection\} do not name; the target still scores high on them. The competitor set describes vehicle-category confusion while part of the actual error mechanism is representational --- a correspondence failure, predicted by the hypothesis to attenuate the signal.
\item \textbf{\texttt{bench} (0.704 vs.\ 0.598, gate failed: AUC $<$ 0.75).} The errors sit on ambiguous semantic boundaries between furniture-like objects (chair/planter scored as bench, real benches captured by \texttt{chair}). Here the competitor names a neighbor category, but the boundary itself is fuzzy in the contract, so competition measures boundary ambiguity as much as error --- and the negative-margin flag degrades accordingly (2/5, \S5).
\item \textbf{CAFE blind (0.739, below the generator score 0.865) vs.\ oracle (0.904).} Competitors generated generically from the claimed concept, without a domain contract, do not name the actual error mechanism, and the margin underperforms the score it was meant to correct. The oracle arm shows the mechanism works when the competitor is the true alternative; the blind arm measures the cost of not knowing it. This is the same correspondence effect at benchmark scale, on human ground truth.
\end{itemize}
Two consequences follow. First, competitor declaration is the scientific core of the method, not a preprocessing detail: the semantic contract must be derived from the domain's error mechanisms (ideally before measurement, as in our frozen protocols), and competitor generation --- by agents, from discovery, or from a first audit pass --- is the open problem that decides whether the method helps or hurts in a new domain. Second, the honest unit of claim is class$\times$contract$\times$domain, not the method in general: demonstrating rigorously when semantic competition works, when it fails, and which factor explains the difference is itself the contribution, and it does not require the margin to succeed on every class. The synonym result fits the same frame at smaller scale: renaming competitors to near-synonyms preserves the ranking at the point estimate but weakens the trigger, because the exact wording changes how well the prompt names the mechanism (\S5); formal non-inferiority is not demonstrated.

\section{Limitations}

Adjudication of our own videos is LLM-based, followed by blind human review by the authors: headline AUCs reproduce or improve under the preserved human labels and the pre-declared quantitative gates pass, but the reviewers are not independent of the hypothesis, no inter-rater agreement statistic is claimed, and the trigger's zero-damage form was refuted by the human labels (1 real flagged in 26). The method, protocols, scores, frozen blinded package, and preserved human responses are released for independent checking. CAFE numbers, by contrast, use that benchmark's human ground truth. Urban samples are enriched suspect-plus-control mixtures, so urban queue precision compares signals rather than estimating production precision; only retail is a full adjudicated population, with wide frame-block CIs. Competitor sets chosen by independent people were not run and remain pending; synonym competitors preserve the ranking at the point estimate with reduced trigger recall, but formal non-inferiority is not demonstrated ($\Delta$AUC CI admits degradation up to 0.075, \S5). Negative-margin trigger precision varies by class (\texttt{person} 24/26, \texttt{car} 8/9, \texttt{bicycle} 1/2, \texttt{bench} 2/5) and is not claimed to generalize across classes or contracts. The embedding-corruption-detection family was compared head-to-head at the same budget on human labels (\S5) and loses to the margin in every scope, but that comparison is the saved-score DINO kNN signal, not an exact SimiFeat reproduction; ObjectLab was not run (it requires cross-validated detector training, and its swap score is undefined for a single class). External human validation by non-author researchers is the main pending validation; additional classes were tested under a frozen protocol (\S5), with only `car` passing its gate. Trigger precision (24/26) is a point estimate whose exact one-sided 95\% lower bound is 0.777 under independence, so superiority over 0.90 is not statistically demonstrated. \texttt{person} and, under its declared contract, \texttt{car} pass their gates; \texttt{bicycle} and \texttt{bench} do not --- the empirical contribution is restricted accordingly; the multi-class general gain is not significant (London AUC 0.623 vs. 0.602, CI including zero) and no multi-class claim is made, and competitor sets are domain hypotheses whose generation is not yet formalized. The auditor is the generator: systematic errors invisible to both target and competitor prompts (flat graphic symbols) escape. External validity was tested on CAFE (\S5): the oracle arm passes and the blind arm is significantly worse than the generator score, so generic per-concept competitors without a domain contract do not sustain an external-audit claim; CAFE is counterfactual by construction, so even the oracle pass is mechanism validity, not natural-error queue precision. Downstream training impact was tested (E09, \S7) and is negative in our design: no gain distinguishable from seed noise, so no downstream claim is made.

\section{Conclusion}

A produced open-vocabulary dataset can audit itself: ask the frozen generator what else each annotation might be, and rank by the margin. The signal replicates across cities, transfers across domains where embedding anomaly inverts, explains itself by name, and supports a correction operation that preserves geometry. It is post-hoc semantic auditing under a limited review budget --- an investigation queue with abstention, precision at a small review budget --- not a universal verifier and not an automatic editor. Calibration by reference distributions was tested under a frozen protocol and rejected: the raw margin, and its meaningful zero, stay. The through-line of every experiment is that efficacy depends on the correspondence between declared competitors and the domain's dominant error mechanisms (\S8): strong for \texttt{person} and \texttt{car}, attenuated for \texttt{bicycle} and \texttt{bench}, and absent for generic competitors without a domain contract (CAFE blind). The remaining work is external human validation by non-author researchers, replication on additional classes with independently defined competitors, broader competitor generation, a faithful ObjectLab comparison, and a downstream design with frequent in-domain contamination. We release the method, frozen protocols, per-ID scores, and analysis code so that each of these can be checked without trusting us.

\appendix
\section{Auxiliary negative results}

\textbf{Tiling recovers little, at false-positive cost.} Adaptive SAHI with a four-signal refusion mechanism recovers 6/56 scale omissions by identity (10.7\%) at 38.6 weighted false positives; a 2$\times$2 grid recovers 11/56 at ~3$\times$ the false positives. Count-based ceilings (20.3\%) overstate identity recovery by 2$\times$. The adaptive gate misses omissions where no prior evidence exists. Tiling remains shadow-mode research, not a dataset change.

\textbf{Independent detector: precise about salience, not novelty.} OWLv2 full-frame, after correcting an instrumental padding error of ours that initially invalidated the result (reported here because adapter validation is now a published gate in our tooling), recovers 20/69 omissions at threshold 0.05 --- but adjudicated added precision is 0.5\% at $\geq$0.05 and 1.8\% at $\geq$0.20. High score means a salient thing, not a new instance. As a tile proposer it rediscovers where the adaptive gate already looks. Both forms are closed.

\textbf{VLM crop judge fails.} Molmo3-4B under a frozen protocol: NO-precision 0.222 against a $\geq$0.70 gate, false-alarm 0.428 against $\leq$0.10. Three generic crop judges have now failed in our setting; the hypothesis, not verification itself, is wrong.

\section{References (selection)}

\noindent Liang et al. From Pixels to Concepts: Do Segmentation Models Understand What They Segment? arXiv:2605.09591, 2026.\\
\noindent Carion et al. SAM 3: Segment Anything with Concepts. arXiv:2511.16719, 2025.\\
\noindent Chen et al. CoCo-SAM3: Harnessing Concept Conflict in Open-Vocabulary Semantic Segmentation. arXiv:2604.19648, 2026.\\
\noindent Bianchi et al. The devil is in the fine-grained details. CVPR 2024. arXiv:2311.17518.\\
\noindent Sieberichs et al. Analyzing Training-Free Corruption Detection for Object Detection Datasets. arXiv:2606.10666, 2026.\\
\noindent Penquitt et al. From Label Error Detection to Correction (REC\checkmark{}D). arXiv:2508.06556, 2025.\\
\noindent Penquitt et al. Learning to Detect Label Errors by Making Them. arXiv:2508.17930, 2025.\\
\noindent Tkachenko et al. ObjectLab. arXiv:2309.00832, 2023.\\
\noindent Northcutt et al. Confident Learning. arXiv:1911.00068, 2019.\\
\end{document}